# StageGate-RSI: Stage-Decoupled Attribution and Statistically Gated Recursive Self-Improvement for Agentic Vulnerability Discovery

**Jingyang Lu*   Jingwei Zhang*   Jialin Yu*†   Ting Liu   Huang Xia   Ke Huang   Paul Zhou   Shawn Yang   Yang Chen   Huayi Li   Yulong Zhang   Zhixian Yan**

Google

{lujingyang, jingweizhang, jlyu}@google.com   (*Equal contribution, †Corresponding author)

**Abstract**

Autonomous vulnerability discovery agents powered by large language models (LLMs) hold significant promise for auditing production codebases, yet enabling these agents to recursively self-improve (RSI) from their own execution trajectories faces three fundamental obstacles: (i) historical benchmark contamination, where embedded patches in issue reports, unpinned call-graph expansion, and draft-creation timestamp misalignment leak ground-truth labels or invert pre/post-fix polarity; (ii) a severe post-fix specificity collapse, where end-to-end agents achieve high pre-fix recall (74.84%–76.96%) but degrade to near-random post-fix specificity (39.22%–43.12%); and (iii) high-variance stochastic optimization, where an irreducible ~14%–15% per-sample trajectory flip rate causes naive reflective evolution to overfit validation noise or trade pre-fix recall for post-fix specificity via threshold-shifting heuristics. We introduce StageGate-RSI, a rigorous framework for evaluating and recursively self-improving multi-turn vulnerability discovery agents. First, we construct two zero-leakage paired benchmarks (PairVuln-Multi with 203 commit pairs and PairVuln-Single with 1,241 commit pairs; 2,888 snapshots in total) via a five-stage automated curation pipeline featuring true merge-order predecessor resolution, AST-equivalent formatting filters, heterogeneous dual-LLM curation, and complete narrative redaction. Second, we decouple Stage-1 hypothesis generation from Stage-2 agentic verification using Teacher-Forced Hypothesis Cards inside a revision-jailed execution kernel with two-tier defensive schema normalization (100% structured output completion, 0.00% evaluation failures). Third, we design a seven-slot RSI outer loop featuring four-quadrant contrastive pair reflection, an independent on-topic scope judge, and a pre-registered multi-gate statistical defense protocol. Across 65+ live evaluation campaigns (~350M tokens), our stage-decoupled attribution reveals that 56.9% of end-to-end post-fix false positives on PairVuln-Single (53.1% pooled across both benchmarks) stem from Stage-1 post-fix topic shift (eliminated by pre-fix hypothesis forcing, which lifts post-fix specificity by +32.36 percentage points to 75.48% and paired accuracy by +14.25 percentage points to 73.23%), while under generic location-only cards ($TF_{\text{loc}}$, where mechanism text is withheld), ~70% of Stage-2 post-fix false alarms pivot to unrelated secondary code smells across model scales. Finally, our gated RSI outer loop neutralizes the Winner's Curse and threshold shifts, achieving +2.26 percentage points confirmed L0 search gain (+0.83 percentage points accuracy and +2.67 percentage points specificity on held-out validation), +1.83 percentage points held-out validation gain (+6.67 percentage points specificity) via section-bounded base rubric (core.md) evolution, and a +19.44 percentage point specificity gain from exploratory L1 read-only shell access (−13.89 percentage points recall, +154.72% tokens; intercepted by our token budget gate).

## 1 Introduction

Large language model (LLM) agents capable of navigating repository call graphs and reasoning over multi-file invariants are increasingly deployed to detect security vulnerabilities and functional defects in industrial software systems. A central scientific goal in agentic software engineering is Recursive Self-Improvement (RSI): enabling an autonomous code-auditing agent to inspect its own historical execution traces, diagnose systematic verification failures, synthesize improved diagnostic workflows or tool-use policies, and promote validated upgrades in a closed loop without manual prompt engineering [4, 6, 7, 8].

Despite rapid progress in reflective prompt optimization on static question-answering and mathematical reasoning benchmarks, translating RSI to production vulnerability discovery exposes three structural pathologies that invalidate standard evaluation and optimization pipelines. First, commit-mined vulnerability benchmarks suffer from pervasive temporal and contextual contamination. Historical issue trackers routinely embed fixing diffs, stack traces, or explicit remediation instructions inside bug descriptions. Moreover, in large monorepos, resolving a pre-fix snapshot via a ticket's creation timestamp (or taking the arithmetic commit predecessor $c - 1$) frequently selects a workspace state prior to bug introduction or a long-lived draft changelist submitted months after the fix, inverting the ground-truth polarity. Even when the entry file is pinned, expanding helper functions against the repository HEAD leaks post-fix callers and callees into the pre-fix context.

Second, when evaluated in a strictly redacted Detection Mode (where all issue narratives and commit messages are stripped), production two-stage vulnerability discovery agents exhibit a striking post-fix specificity collapse. A reliable vulnerability detector must not only identify defects in pre-fix code (Recall / TPR) but also confirm that the vulnerability has been neutralized in the immediately following patched revision (Specificity / TNR). In end-to-end evaluation, baseline agents achieve 74.84%–76.96% pre-fix recall yet collapse to 39.22%–43.12% post-fix specificity—falsely flagging patched code in nearly 60% of cases. Because end-to-end scoring conflates Stage-1 hypothesis proposal with Stage-2 multi-turn verification, prior evaluations could not determine whether post-fix false alarms arise because the verifier fails to comprehend the patch or because the proposer shifts its hypothesis to a secondary code smell once the primary bug is fixed.

Third, multi-turn agentic code auditing operates in a high-variance stochastic regime characterized by an irreducible ~14%–15% per-sample verdict flip rate across identical runs. When reflective optimizers propose candidate rules on small validation batches, they fall prey to two statistical traps: (i) the Winner's Curse [2], where the highest-scoring candidate among B branches merely rides a positive sampling fluctuation and regresses upon re-evaluation; and (ii) covert operating-point shifts [3, 5], where reflecting on isolated false-positive trajectories causes the proposer to synthesize blanket dismissal heuristics that boost post-fix specificity only by sacrificing pre-fix recall along a fixed discriminative frontier.

In this paper, we present StageGate-RSI, an end-to-end methodological and systems framework designed to resolve these three challenges. Crucially, while paired benchmarks, teacher forcing, verbal reflection, and statistical testing have been studied in isolation, we show that in multi-turn vulnerability verification these mechanisms are strictly co-dependent: stage-decoupled attribution isolates the verification gradient from Stage-1 post-fix topic shift (which causes a 94.2% category switch and drives 56.9% of end-to-end post-fix false positives on PairVuln-Single and 53.1% pooled), hypothesis-scoped attribution and section-bounded rubric evolution resolve the prompt hierarchy conflict (~70% off-topic post-fix bug hunting and 12%–15% lucky off-topic pre-fix true positives), four-quadrant contrastive pair reflection prevents one-sided threshold shifts (−16.7 percentage points recall collapse under isolated reflection), and multi-gate statistical defense filters out irreducible $T = 0.0$ multi-turn execution variance (~14% flip rate) and the Winner’s Curse. Rather than treating the agent as a monolithic black box, StageGate-RSI unifies automated zero-leakage paired benchmark construction, teacher-forced stage-wise credit assignment, and statistically gated contrastive self-improvement. Specifically, our work makes four primary contributions:

**1. Zero-Leakage Paired Vulnerability Benchmarks (Section 3):** We design a five-stage automated curation pipeline combining connected bug-family partitioning, true merge-order predecessor resolution, AST-equivalent formatting filters, blind dual-model curation (Gemini 2.5 Flash and Gemini 2.5 Pro) with judge arbitration across eight mechanical exclusion gates, and verbatim quote verification. This pipeline yields PairVuln-Multi (203 pairs / 406 snapshots) and PairVuln-Single (1,241 pairs / 2,482 snapshots) with 100% narrative redaction.

**2. Stage-Decoupled Attribution via Teacher-Forced Hypothesis Cards (Section 4.1–4.2):** We separate the immutable evaluation kernel (enforcing revision-pinned call-graph sandboxing and two-tier defensive schema normalization that guarantees 100% structured output completion (0.00% evaluation failures) when auditing security-adjacent code) from the evolvable policy bundle shell. Using Pre-Fix Hypothesis Forcing ($\text{TF}_{\text{hyp}}$), we prove that 56.9% of end-to-end post-fix false positives on PairVuln-Single (53.1% pooled; 37.1% on PairVuln-Multi) are caused by Stage-1 post-fix topic shift; holding the pre-fix hypothesis constant across paired revisions lifts post-fix specificity by +32.36 percentage points (43.12% → 75.48%) and paired accuracy by +14.25 percentage points (58.98% → 73.23%).

**3. Contrastive Pair Reflection and Pre-Registered Statistical Defense (Section 4.3):** We formulate a seven-slot RSI outer loop that pairs four-quadrant contrastive failure clusters with analogous solved anchor pairs, and guards promotion via disjoint mining/scoring splits ($D_{\text{mine}} \neq D_{\text{score}}$), replicated root baselines (Root × k), symmetric Pareto group floors, token-budget bounds, and mandatory confirmation replicates.

**4. Diagnostic Laws of Agentic Verification and Evolution (Section 5):** Through 65+ live evaluation campaigns (~350M tokens), zero-temperature ($\text{T} = 0.0$) ablations, and foundation-model scaling studies, we prove that the ~14% trajectory flip rate is invariant to greedy decoding, establish that under generic location-only cards ($TF_{\text{loc}}$, where mechanism text is stripped), ~70% of Stage-2 post-fix false alarms pivot to unrelated secondary code smells due to a prompt hierarchy conflict with the base rubric (mitigated by +6.67 percentage points held-out specificity when evolving core.md directly), and demonstrate how L1 declarative harness evolution unlocks a +19.44 percentage point specificity gain (while trading −13.89 percentage points pre-fix recall and +154.72% token overhead, appropriately intercepted by our acceptance gates).

## 2 Related Work

**Vulnerability Detection and Repair Benchmarks.** Static vulnerability datasets mined from open-source commits—such as Devign [12], Big-Vul [10], PrimeVul [9], and CleanVul [11]—evaluate models on isolated function snippets without interactive repository navigation. Subsequent analyses have shown that commit-mined datasets suffer from high label noise due to tangled refactoring commits, formatting reflows, and temporal leakage across duplicate bug reports [9]. While agentic software engineering benchmarks such as SWE-bench [16] provide repository-level environments, they supply the human-written issue description as input and evaluate patch generation against fail-to-pass unit tests, rather than testing whether an autonomous auditor can discover unannounced vulnerabilities and distinguish vulnerable code from its remediated counterpart without false alarms. StageGate-RSI bridges this gap by pairing every fixing commit with its true merge-order predecessor in a revision-jailed call-graph sandbox with all issue narratives scrubbed. Concurrent work on Co-RedTeam [15] orchestrates multi-agent security discovery and dynamic proof-of-concept exploit synthesis (triggering ASAN/TSAN crashes) in sandboxed runtime environments; StageGate-RSI addresses the complementary static and agentic verification regime where dynamic exploit harnesses are unavailable for arbitrary historical commits, introducing Teacher-Forced Hypothesis Cards ($\text{TF}_{\text{loc}}$ vs. $\text{TF}_{\text{hyp}}$) to eliminate the 59%–61% post-fix false-positive bottleneck. Similarly, whereas Shi et al. [13] demonstrate on 48 industrial sanitizer bugs that LLM-as-a-Judge patch evaluation requires human-in-the-loop per-bug rubric refinement to reach high evaluation consensus ($\kappa = 0.75$), StageGate-RSI extends rubric-grounded judgment to zero-human-in-the-loop multi-turn vulnerability verification, uncovering the Prompt Hierarchy Conflict between base discovery mandates (core.md) and appended scope rules (ext.md) and automating rubric evolution via statistically gated section replacement.

**Reflective Prompt Optimization and Self-Improving Agents.** Recent frameworks automate prompt and agent optimization by treating natural-language instructions as mutable parameters updated via verbal feedback, including Reflexion [7], Promptbreeder [4], TextGrad [8], MIPROv2 [6], GEPA [1], and ReasoningBank [14]. However, existing optimizers typically inspect failed episodes in isolation and evaluate candidates using single-run point estimates on static validation sets. As we show in Section 5.4, applying single-sample reflection to binary code verification induces severe false-positive suppression bias: when the proposer inspects isolated false alarms on patched code, it emits blanket category exclusions that collapse pre-fix recall by up to −20.8 percentage points. Our Contrastive Pair Reflection (CPR) mechanism resolves this by grouping ($x_{\text{pre}}$, $x_{\text{post}}$) outcomes jointly across four transition quadrants and anchoring each failure cluster against a solved (1, 0) reference pair. Whereas ReasoningBank [14] distills successful and failed trajectories into abstract reasoning strategies paired with test-time scaling (MaTTS), we show that in binary (pre-fix, post-fix) verification, test-time majority voting (vote_k = 3) yields only +1.00 percentage point at a 300% token cost multiplier due to a 29.0% deterministically wrong core, and un-paired failure reflection induces a −16.7 to −20.8 percentage point recall collapse—requiring Four-Quadrant Contrastive Pair Reflection ((1, 1) and (0, 0) anchored against (1, 0)) coupled with six-gate statistical hypothesis testing.

**Selective Classification, Operating-Point Shifts, and Post-Selection Inference.** In statistical decision theory, altering a classifier's decision threshold trades sensitivity (TPR) for specificity (TNR) along an unchanged receiver operating characteristic (ROC) curve without improving underlying discriminative capacity [3, 5]. Furthermore, selecting the best candidate among B stochastic branches introduces upward post-selection bias—the Winner's Curse—scaling as $O(\sigma \sqrt{(\log B)})$ [2]. In multi-turn LLM agents where multi-turn tool-use trajectories exhibit an empirical ~14.7% per-sample flip rate even under greedy decoding ($T = 0.0$), single-gate accuracy improvements frequently mask one-sided threshold shifts or sampling spikes. StageGate-RSI integrates pre-registered Minimum Detectable Effect (MDE) rulers, symmetric Pareto group floors, and two-stage confirmation replicates directly into the evolutionary acceptance operator.

## 3 Paired Vulnerability Benchmark Construction

### 3.1 Problem Formulation and Scoped Paired Metrics

Consider a curated benchmark cohort consisting of N historical bug-fix pairs. Each pair $i \in \{1, ..., N\}$ is anchored by a fixing commit $c_i^{\text{post}}$ and its immediate file-history merge-order predecessor $c_i^{\text{pre}}$ on the modified source files, yielding 2N revision-jailed evaluation instances:

$$X = \{ (x_i^{\text{pre}}, y_i^{\text{pre}} = 1),\ (x_i^{\text{post}}, y_i^{\text{post}} = 0) \}_{i=1}^{N} \qquad (1)$$

where each instance $x_i^s = (r_i^s, F_i, C_i)$ encapsulates the revision-jailed repository filesystem $r_i^s \in \{\text{pre}, \text{post}\}$, the target function mask $F_i$ (constrained to be byte-identical across pre and post snapshots), and the task context $C_i$ (containing zero bug titles or commit messages in Detection Mode). An agent policy $\pi_\theta$, parameterized by an evolvable artifact bundle $\theta \in \Theta$, maps an unlabelled input $x_i^s$ over a multi-turn tool trajectory to a binary verdict $\hat{y}_i^s \in \{0, 1\}$ and a natural-language diagnostic rationale $r_i^s$, i.e., $\pi_\theta(x_i^s) = (\hat{y}_i^s, r_i^s)$.

In production deployment, false negatives on vulnerable code (cost $c_{\text{FN}}$) and false positives on remediated code (cost $c_{\text{FP}}$) incur asymmetric Bayes risk:

$$R(\pi_\theta) = c_{\text{FN}} \cdot \Pr(\hat{y}_i^{\text{pre}} = 0 \mid y_i^{\text{pre}} = 1) + c_{\text{FP}} \cdot \Pr(\hat{y}_i^{\text{post}} = 1 \mid y_i^{\text{post}} = 0) \qquad (2)$$

Because every cohort is exactly balanced between N positive pre-fix snapshots and N negative post-fix snapshots, the empirical Pre-Fix Recall (TPR), Post-Fix Specificity (TNR), and Standard Paired Accuracy ($A_{\text{orig}}$) are given by:

$$\text{TPR}(\pi_\theta) = (1 / N) \sum_{i=1}^{N} \mathbf{I}(\hat{y}_i^{\text{pre}} = 1), \qquad \text{TNR}(\pi_\theta) = (1 / N) \sum_{i=1}^{N} \mathbf{I}(\hat{y}_i^{\text{post}} = 0),$$

$$A_{\text{orig}}(\pi_\theta) = \frac{1}{2} [ \text{TPR}(\pi_\theta) + \text{TNR}(\pi_\theta) ] \qquad (3)$$

At the pair level, each commit pair i falls into one of four joint transition quadrants $(\hat{y}_i^{\text{pre}}, \hat{y}_i^{\text{post}}) \in \{0, 1\}^2$: (i) Exact Discrimination (1, 0), where the agent flags the vulnerability before the fix and clears the code after the fix; (ii) Post-Fix False Positive (1, 1), where the agent flags both revisions; (iii) Pre-Fix False Negative (0, 0), where the agent clears both revisions; and (iv) Inverted Verdict (0, 1), where the agent clears the vulnerable revision but accuses the patched revision. Letting $N_{u,v}$ denote the count of pairs in state (u, v), algebraically expanding Equation (3) shows that net paired accuracy exceeds the 50% random baseline strictly by half the net margin between exact discriminations and inversions:

$$A_{\text{orig}}(\pi_\theta) - ½ = (N_{1,0} - N_{0,1}) / (2N) \qquad (4)$$

While $A_{\text{orig}}$ measures raw binary discrimination, our trajectory forensics (Section 5.3) reveal a subtle evaluation loophole: when inspecting a pre-fix snapshot $x_i^{\text{pre}}$ under a specific hypothesis $h_i^*$, an agent may dismiss $h_i^*$ yet output $\hat{y}_i^{\text{pre}} = 1$ by accusing an unrelated secondary code smell. Under $A_{\text{orig}}$, this off-topic accusation is rewarded as a True Positive; consequently, when a self-improved policy suppresses off-topic bug hunting, $A_{\text{orig}}$ falsely penalizes it as a recall regression. To eliminate this distortion, we introduce a greedy-decoded ($T = 0.0$) LLM Scope Judge $J_{\text{scope}}(r_i^{\text{pre}}, h_i^*) \in \{0, 1\}$ that verifies whether the agent's diagnostic rationale matches the specific defect locus and mechanism in $h_i^*$ (prompt SHA-256: 072d0477, 100% self-consistency across 100/100 calibration pairs; note that when forcing = gt_strict withholds the mechanism text of $h_i^*$ from $\pi_V$, $J_{\text{scope}}$ measures how often the unanchored verifier diverges from the primary pre-fix defect mechanism), **yielding Scop**ed Re**call and Scoped Paired** Accuracy (where $A_{\text{scoped}}$ retains raw $\text{TNR}(\pi_\theta)$ as a conservative lower bound that penalizes any post-fix alarm, while in Section 5.3 we also report symmetric On-Topic Scoped Specificity $\text{TNR}_{\text{on-topic}}(\pi_\theta) = 1 - (1/N) \sum_{i=1}^{N} \text{I}(\hat{y}_i^{\text{post}} = 1 \wedge J_{\text{scope}}(r_i^{\text{post}}, h_i^*) = 1)$, which counts only post-fix alarms that falsely re-assert the remediated defect $h_i^*$ and treats off-topic secondary claims on $x_i^{\text{post}}$ as unadjudicated relative to $h_i^*$):

$$\text{TPR}_{\text{scoped}}(\pi_\theta) = (1 / N) \sum_{i=1}^{N} \mathbf{I}(\hat{y}_i^{\text{pre}} = 1 \;\wedge\; J_{\text{scope}}(r_i^{\text{pre}}, h_i^*) = 1),$$

$$A_{\text{scoped}}(\pi_\theta) = ½ \, [\, \text{TPR}_{\text{scoped}}(\pi_\theta) + \text{TNR}(\pi_\theta) \,] \qquad (5)$$

## 3.2 Five-Stage Automated Agentic Curation Pipeline

Constructing a leakage-free paired benchmark from historical monorepo records requires overcoming three sources of label corruption: (i) inline unified diffs and remediation hints embedded in bug descriptions; (ii) revision misalignment, where draft-creation commits predate vulnerability introduction and arithmetic predecessors ($c - 1$) correspond to unrelated commits submitted after c; and (iii) non-functional commits such as syntactic formatting reflows, flag-gated workarounds, or purely defensive refactoring. We address these through the Five-Stage Automated Agentic Curation Pipeline illustrated in Figure 1.

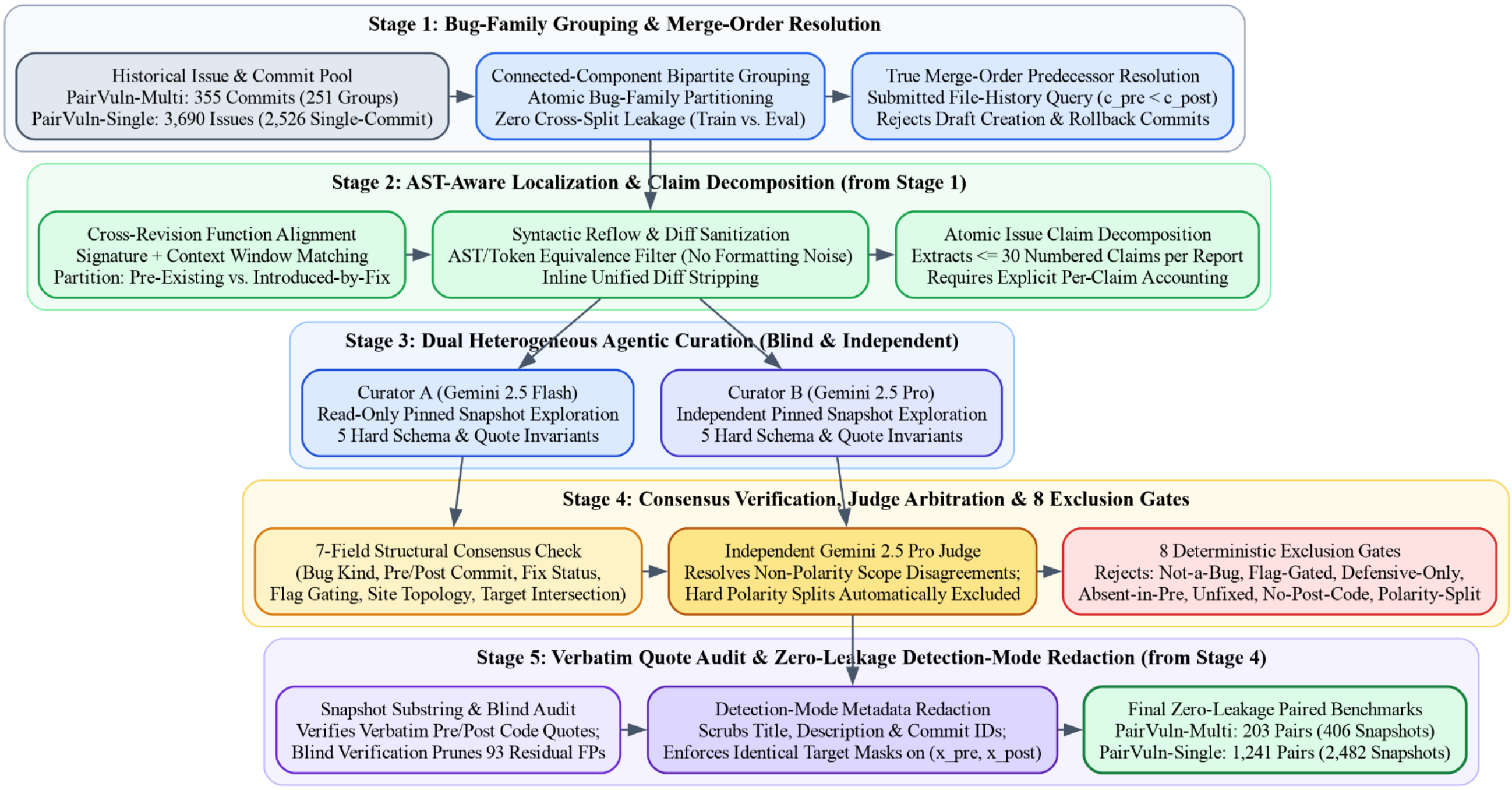

*Figure 1: Five-Stage Automated Paired Vulnerability Curation & Zero-Leakage Redaction Pipeline. Candidate bug-fix commits pass through connected-component family partitioning, true merge-order predecessor resolution, AST-equivalent formatting filters,*

*independent dual-LLM curation (Gemini 2.5 Flash and Gemini 2.5 Pro), judge arbitration across eight mechanical exclusion gates, and verbatim quote verification before Detection-Mode redaction.*

**Stage 1 (Bug-Family Grouping and Merge-Order Resolution).** Because a single underlying defect often spans duplicate issue reports or follow-up commits, Stage 1 constructs a bipartite graph over issues and commits mined from internal issue trackers and automated static/agentic scanners across historical, already-remediated defects and sanitizer issues, extracting connected components as atomic bug families. Each connected component is assigned in its entirety to either the training/search split or the held-out evaluation split via deterministic hashing, guaranteeing zero cross-split family leakage. For each candidate fixing commit c, Stage 1 queries the version control system's submitted file-history log along the modified source paths to identify the exact commit immediately preceding c in submission order, discarding rollbacks and non-code configuration commits.

**Stage 2 (AST-Aware Localization and Claim Decomposition).** Stage 2 aligns functions across ($c_{\text{pre}}$, $c_{\text{post}}$) using a composite similarity score over function names, normalized signatures, file paths, and 5-line context windows. To prevent syntactic formatting commits from entering the benchmark, modified functions are compared via abstract syntax tree (AST) dumps in Python and comment/whitespace token stripping in C++, Go, Java, and Rust; hunks that are syntactically equivalent are discarded. Candidate functions are strictly partitioned into functions pre-existing in $c_{\text{pre}}$ versus helpers newly introduced by the fix (which cannot be selected as pre-fix vulnerable loci). Simultaneously, inline diffs are stripped from issue reports, and each report is decomposed into up to 30 numbered atomic claims.

**Stage 3 (Independent Dual Heterogeneous Agentic Curation).** Each candidate packet is audited independently by two heterogeneous model families—Curator A (Gemini 2.5 Flash) and Curator B (Gemini 2.5 Pro)—inside a read-only snapshot inspection loop. Neither curator can observe the other's trajectory. A mechanical submission validator enforces five hard invariants: (1) selected pre/post commits must belong to the candidate set; (2) every selected vulnerable function must exist in the pre-fix snapshot; (3) every decomposed report claim must be classified as fixed in code, unfixed, collateral refactoring, or non-defect context; (4) fixed verdicts must supply verbatim, non-empty code quotes from both pre-fix and post-fix files; and (5) each defect must be categorized into Memory/Boundary Safety (historical CWE/sanitizer boundary violation) or Concurrency/Functional Robustness (crash, race condition, deadlock, data corruption, or leak).

**Stage 4 (Consensus Check, Judge Arbitration, and Exclusion Gates).** Stage 4 compares Curator A and Curator B across seven structural fields: defect category, primary commit, post commit, fix status, flag gating, site topology, and non-empty vulnerable function intersection. Pairs achieving full consensus are accepted directly. Under the strict single-commit protocol, any polarity split on fix status (where one curator rules FIXED and the other rules NOT-FIXED or PARTIAL) triggers immediate exclusion without override. On non-polarity scope disagreements, an independent Gemini 2.5 Pro Judge arbitrates over both curators' rationales and raw snapshots. Finally, eight deterministic exclusion gates reject any pair exhibiting non-bug refactoring, feature-flag gating, defensive-only hardening, defect absence in $c_{\text{pre}}$, incomplete remediation, or missing quotes.

**Stage 5 (Verbatim Quote Verification and Detection-Mode Redaction).** Stage 5 mechanically verifies every verbatim code quote against the pinned repository filesystem and cross-checks the single-commit cohort against an independent blind verification pass over 1,617 candidate groups (pruning 93 residual ambiguous fixes). Finally, Detection-Mode cohorts are emitted by scrubbing all titles, descriptions, and commit identifiers, leaving only the pinned snapshot revisions and identical target function masks. Table 1 summarizes the curation funnel and structural composition of the resulting **PairVuln-Multi** (203 pairs) and **PairVuln-Single** (1,241 pairs) benchmarks. All benchmark instances represent historical, already-remediated code changes; for data governance and confidentiality, zero proprietary source code, internal file paths, commit hashes, or bug IDs are included in this manuscript or external artifacts (all reflection trajectories are mechanically identifier-scrubbed via PairMiner); no code, prompts, or benchmark data are released externally with this paper.

**Table 1: Curation funnel yield and structural stratification of PairVuln-Multi (203 pairs / 406 snapshots) and PairVuln-Single (1,241 pairs / 2,482 snapshots).**

| Pipeline Stage / Stratification Dimension | PairVuln-Multi (General) | PairVuln-Single (Strict 1-Commit) | Held-Out Single-Commit Eval Split | Methodological Guarantee / Slice Definition |
|---|---|---|---|---|
| 1. Raw Historical Issue Pool | 355 Commits (251 Groups) | 3,690 Bugs (3,496 Groups) | — | Historical, already-remediated sanitizer & robustness issues |
| 2. Stage 1–2 Structural & AST Filter | 251 Groups (100.0%) | 2,526 Groups (72.3%) | — | Removes multi-commit chains (970), rollbacks & reflows |
| 3. Stage 3–4 Dual-Curator + 8 Gates | 203 Groups (80.9%) | 1,334 Groups (52.8%) | — | 55.6% dual consensus + 44.4% Pro Judge arbitration |
| **4. Stage 5 Blind Audit & Final Yield** | **203 Pairs (406 Snaps)** | **1,241 Pairs (2,482 Snaps)** | **310 Pairs (620 Snaps)** | **93 residual FPs pruned; 100% narrative redaction** |
| Split: Train/Search vs. Held-Out Eval | 135 Train / 68 Eval | 931 Train / 310 Eval | 0 Train / 310 Eval | Connected-component family isolation (0 leaks) |
| **Defect Taxonomy: Memory/Boundary Safety vs. Concurrency/Functional Robustness** | 183 (90.1%) / 20 (9.9%) | 1,016 (81.9%) / 225 (18.1%) | 253 (81.6%) / 57 (18.4%) | Already-remediated memory/boundary safety vs. concurrency/robustness |
| Topology: Single-Site vs. Multi-Site | 127 (62.6%) / 76 (37.4%) | 870 (70.1%) / 371 (29.9%) | 221 (71.3%) / 89 (28.7%) | 1 modified vulnerable function vs. >= 2 functions |

# 4 Methodology: Stage-Decoupled Recursive Self-Improvement

## 4.1 Two-Stage Attribution via Teacher-Forced Hypothesis Cards

In production vulnerability discovery, auditing a repository target x proceeds as a two-stage Markov process: (1) a Hypothesis Proposer $\pi_H$ inspects the target function and its depth-2 call-graph neighborhood at snapshot x to formulate a structured vulnerability hypothesis $\mathrm{h} \sim \mathrm{Pr}_H(h \mid x)$ specifying a suspected CWE category, affected lines, and failure mechanism; and (2) an Agentic Verifier $\pi_V$ interactively queries caller/callee implementations over up to $T_{\mathrm{max}} = 25$ tool turns to output a final binary verdict $\hat{y} \sim \mathrm{Pr}_V(\hat{y} \mid x, h)$. Marginalizing over the latent hypothesis yields the end-to-end detection probability:

$$\mathrm{Pr}_{\mathrm{E2E}}(\hat{y} = 1 \mid x) = \sum_{h \in H} \mathrm{Pr}_V(\hat{y} = 1 \mid x, h) \cdot \mathrm{Pr}_H(h \mid x) \qquad (6)$$

While this cascaded formulation is natural for open-ended scanning, evaluating $\mathrm{Pr}_{\mathrm{E2E}}$ on paired $(x_i^{\mathrm{pre}}, x_i^{\mathrm{post}})$ snapshots introduces two severe confounding effects. First, internal chain-of-thought tokens account for 63.7% of Stage-1 output volume, and minor phrasing variations in h cascade into Stage 2 to drive 74.4% (29/39) of all run-to-run verdict flips. Second, and more fundamentally, Stage 1 induces Post-Fix Topic Shift. On the vulnerable snapshot $x_i^{\mathrm{pre}}$, the true defect is present, and $\pi_H$ references the exact identifiers modified by the fix in 96.55%–98.18% of pairs. On the remediated snapshot $x_i^{\mathrm{post}}$, however, the primary vulnerability has been patched. Because $\pi_H$ is prompted to propose a vulnerability hypothesis for the target function, it does not report that the earlier bug was fixed; instead, it invents a new secondary suspicion on untouched lines of the function (whereas Stage 1–4 curation filters out all 970 multi-commit bug families and requires dual-curator verification that zero reported claims remain unfixed in $c_i^{\mathrm{post}}$, any unanchored secondary suspicion on $x_i^{\mathrm{post}}$ conflates patch verification with open-ended scanning of untouched lines). Quantitatively, identifier Jaccard overlap between $h_i^{\mathrm{pre}}$ and $h_i^{\mathrm{post}}$ collapses to 16.25%–17.98%, with 94.2% of pairs switching to a different defect category on $x_i^{\mathrm{post}}$. Consequently, end-to-end evaluation tests the verifier $\pi_V$ on two completely different hypotheses across the two halves of the same commit pair.

To isolate Stage-2 verification quality $\Pr_V(\hat{y} \mid x, h)$ from Stage-1 post-fix topic shift, we decouple the two stages via Teacher-Forced Hypothesis Cards. Both $x_i^{\text{pre}}$ and $x_i^{\text{post}}$ receive a byte-identical hypothesis card $h_i^*$ constructed strictly from pre-fix information (with zero post-fix or diff leakage):

$$\Pr\nolimits_{\text{TF}}(\hat{y}_i^s = 1 \mid x_i^s) = \Pr\nolimits_V(\hat{y}_i^s = 1 \mid x_i^s, h_i^*), \quad s \in \{\text{pre}, \text{post}\} \tag{7}$$

We operationalize Equation (7) under two leakage-free forcing regimes: (i) Location-Oracle Forcing ($\text{TF}_{\text{loc}}$), which constructs a minimal card naming only the pre-fix vulnerable function identifiers and broad defect class (Security vs. Robustness), testing whether $\pi_V$ can independently localize and verify the defect mechanism; and (ii) Pre-Fix Hypothesis Forcing ($\text{TF}_{\text{hyp}}$), which executes frozen $\pi_H$ exclusively on the pre-fix snapshot $x_i^{\text{pre}}$ to obtain a concrete hypothesis $h_i^{\text{pre}}$, strips line-number anchors so line-offset shifts do not leak edit locations, and supplies the identical $h_i^{\text{pre}}$ card to $\pi_V$ on both $x_i^{\text{pre}}$ and $x_i^{\text{post}}$.

## 4.2 Immutable Execution Kernel vs. Evolvable Policy Shell

To guarantee that recursive self-improvement modifies only the agent's diagnostic policy without gaming the evaluation harness or escaping the revision sandbox, StageGate-RSI enforces a strict architectural firewall between an Immutable Execution Kernel and an Evolvable Policy Shell, depicted in Figure 2.

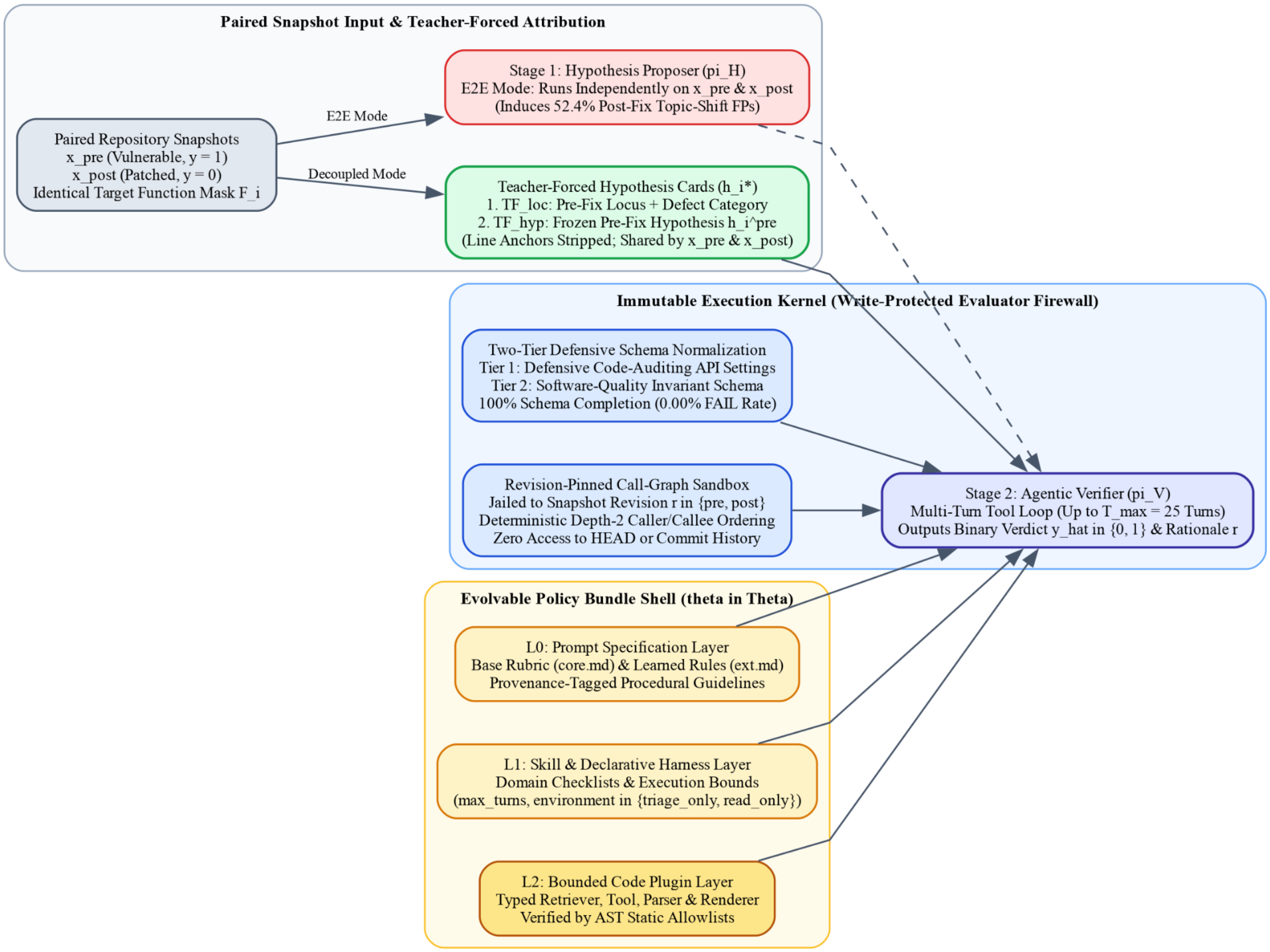

*Figure 2: Two-Stage Teacher-Forced Decoupling and Immutable Kernel vs. Evolvable Bundle Shell Architecture. Teacher-Forced Hypothesis Cards ($h_i^*$) hold the diagnostic target constant across pre-fix and post-fix revisions, while the write-protected Execution Kernel enforces revision-pinned sandboxing and two-tier defensive schema normalization, and outer-loop evolution (RQ3–RQ4) optimizes the Evolvable Policy Shell ($\theta$) under $TF_{\text{loc}}$.*

**Immutable Execution Kernel.** The kernel is write-protected from the outer loop, fingerprinted by a cryptographic SHA-256 digest of its code and scoring configuration, and enforces three invariants: (1) Revision-Pinned Call-Graph Sandboxing, which jails all file reads, symbol lookups, and deterministically sorted depth-2 caller/callee queries to the exact snapshot revision $r_i^s$, blocking any access to repository HEAD or version-control logs; (2) Two-Tier *Defensive Schema Normalization (Structured Output Recovery)*, which configures standard defensive code-auditing API settings when security-adjacent identifiers in historical patches trigger conservative false-positive safety filters during automated batch auditing (Tier 1) and normalizes the output contract around software-quality invariant verification rather than offensive exploitability (Tier 2), guaranteeing 100% structured schema completion (0.00% evaluation failures) across all 2,888 snapshots; and (3) Transient Fault Recovery, combining per-turn exponential backoff with an automated end-of-batch requeue pass.

**Evolvable Policy Shell (L0–L2 Hierarchy).** The modifiable policy $\theta$ is packaged as a content-addressed artifact bundle organized across a capability hierarchy: Layer L0 (Prompt Specification) governs append-only procedural verification rules (ext.md) with mandatory provenance tags as well as section-bounded edits to the base rubric (core.md); Layer L1 (Declarative Harness & Skills) governs domain checklists and bounded execution parameters such as maximum turn budget $T_{\text{max}} \in [5, 40]$ and tool environment scope $\in$ {triage-only, read-only}; and Layer L2 (Bounded Code Plugins) governs typed Python retrieval, parsing, and rendering hooks verified against static AST import allowlists.

## 4.3 Contrastive Pair Reflection and Multi-Gate Statistical Acceptance

To evolve the policy bundle $\theta$ without succumbing to threshold-shifting heuristics or stochastic flip noise, we design a seven-slot RSI outer loop (Figure 3) centered on Contrastive Pair Reflection (CPR) and a pre-registered multi-gate statistical defense protocol.

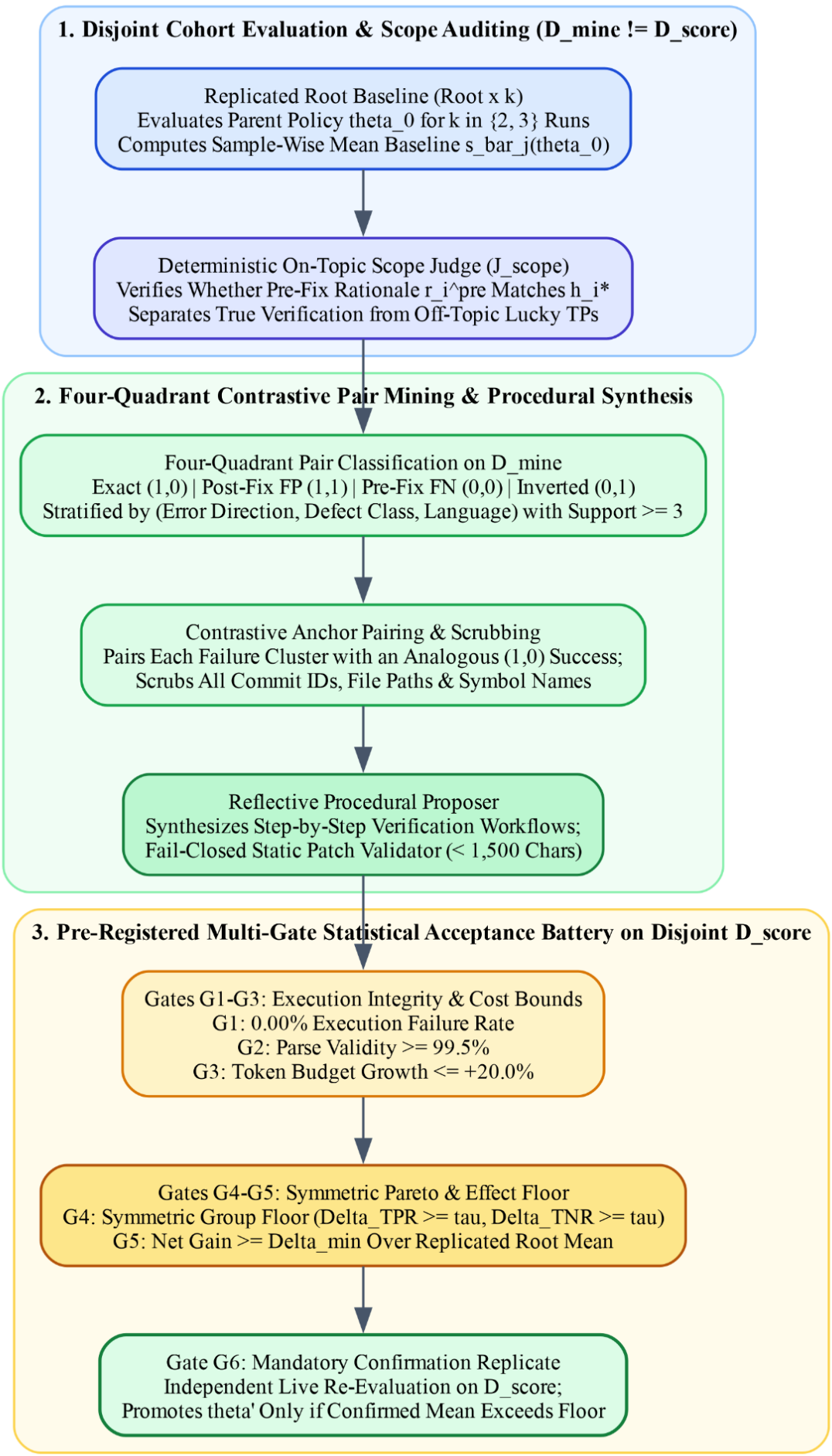

*Figure 3: Pluggable 7-Slot RSI Outer Loop, Four-Quadrant Contrastive Pair Mining, and Pre-Registered Multi-Gate Statistical Defense. Candidate mutations are synthesized from contrastive (1, 1) and (0, 0) failure clusters anchored against (1, 0) successes on $D_{\text{mine}}$, and must survive six sequential statistical and cost gates on disjoint $D_{\text{score}}$.*

**Contrastive Four-Quadrant Pair Mining.** Rather than clustering failed single snapshots in isolation, our PairMiner joins the pre-fix and post-fix traces of each pair i on a dedicated mining cohort $D_{\text{mine}}$ into its transition quadrant $(\hat{y}_i^{\text{pre}}, \hat{y}_i^{\text{post}}) \in \{(1, 0), (1, 1), (0, 0), (0, 1)\}$. Failed pairs in (1, 1) (post-fix false positives) and (0, 0) / (0, 1) (pre-fix false negatives and inversions) are stratified by (error direction, defect class, language) subject to a minimum support quorum of $m \geq 3$ pairs so the proposer never optimizes singleton anomalies. Crucially, each failure cluster is paired with a contrastive (1, 0) exact-success reference pair from the same (defect class, language) stratum, and all commit IDs, file paths, and project-specific identifiers are scrubbed prior to reflection. Candidate branch slots B alternate deterministically between false-positive and false-negative clusters, and the reflective proposer is constrained to emit step-by-step procedural verification workflows validated by a fail-closed static checker (< 1,500 characters).

**Pre-Registered Statistical Rulers and Six-Gate Acceptance.** Given K independent baseline replications of the parent policy $\theta_0$ over 2N samples on a strictly disjoint scoring cohort $D_{\text{score}}$ ($D_{\text{mine}} \cap D_{\text{score}} = \varnothing$), let $\mu_{\text{Agr}}$ denote the mean pairwise sample agreement rate and $W_{95\%}$ denote the mean half-width of the 95% paired bootstrap $\Delta F_1$ ($B = 2{,}000$; alongside the Newcombe paired accuracy) confidence interval across replication pairs. The empirical Minimum Detectable Effect (MDE at 80% power, one-sided directional $\alpha = 0.05$ with $z_{0.95} = 1.645$; or $1.429 \cdot W_{95\%}$ for two-sided $\alpha = 0.05$ with $z_{0.975} = 1.96$), the exploration floor $\Delta_{\text{min}}$, and the McNemar critical discordant net-win threshold $(b - c)_{\text{crit}}$ are calibrated as:

$$\text{MDE}_{\text{emp}} = [ (z_{0.95} + z_{0.80}) / z_{0.975} ] \cdot W_{95\%} \approx 1.269 \cdot W_{95\%},$$

$$\Delta_{\text{min}} = \max(W_{95\%} / 1.96,\ 0.5 \cdot \text{MDE}_{\text{emp}}), \quad (b - c)_{\text{crit}} = \lceil 1.96 \sqrt{(2N(1 - \mu_{\text{Agr}}))} \rceil \qquad (8)$$

where b and c count samples where the child policy corrects or regresses relative to the parent policy, respectively. Each candidate $\theta'$ is scored against the sample-wise replicate average $s_{j,K}(\theta_0) = (1/K) \sum_{r=1}^{K} s_j^{(r)}(\theta_0)$ (reducing baseline variance by 1/K) and must pass a Symmetric Pareto Group Floor requiring both pre-fix recall and post-fix specificity deltas to remain above $\tau_{\text{floor}} \leq 0$:

$$\Delta_{\text{pre}}(\theta', \theta_0) = \text{TPR}(\theta') - \text{TPR}_K(\theta_0) \geq \tau_{\text{floor}} \quad \wedge \quad \Delta_{\text{post}}(\theta', \theta_0) = \text{TNR}(\theta') - \text{TNR}_K(\theta_0) \geq \tau_{\text{floor}} \qquad (9)$$

Any candidate surviving the initial scoring gates must pass an independent confirmation replicate on $D_{\text{score}}$ before promotion. Algorithm 1 formalizes the complete outer-loop optimization procedure.

**Algorithm 1: Contrastive Pair Reflection and Statistically Gated Recursive Self-Improvement**

Inputs: Root policy bundle $\theta_0$; disjoint cohorts $D_{\text{mine}}$, $D_{\text{score}}$ ($D_{\text{mine}} \cap D_{\text{score}} = \varnothing$); root replicates K; branch factor B; thresholds ($\Delta_{\text{min}}$, $\tau_{\text{floor}}$, $\tau_{\text{tok}} = +20\%$).

1: Baseline Calibration (Root × K): Execute $\theta_0$ for K independent runs on $D_{\text{score}}$; compute sample-wise mean baseline $s_{j,K}(\theta_0)$, $\text{TPR}_K(\theta_0)$, $\text{TNR}_K(\theta_0)$, and total tokens $\text{T}(\theta_0)$.

2: Four-Quadrant Contrastive Mining: Evaluate $\theta_0$ on $D_{\text{mine}}$; partition pairs into (1,0), (1,1), (0,0), (0,1). Group failed pairs by ($d_{\text{err}} \in$ {FP, FN}, bug-kind, lang) with support $\geq 3$, attach a matched (1,0) anchor pair, and scrub all identifiers.

3: Balanced Procedural Proposal: For b = 1, ..., B (alternating FP and FN clusters), synthesize procedural workflow patch $\delta_b$ via ReflectiveProposer and verify static invariants via PatchValidator to form $\theta_b = \theta_0 \oplus \delta_b$.

4: Multi-Gate Screening on $D_{\text{score}}$: For each valid $\theta_b$, evaluate on $D_{\text{score}}$ and enforce:

- Gate $G_1$ (Execution Integrity): $\text{FAIL}_{\text{rate}} == 0.00\%$ and Gate $G_2$ (Schema Validity): $\text{parse}_{\text{rate}} \geq 99.5\%$.
- Gate $G_3$ (Token Budget): $[\text{T}(\theta_b) - \text{T}(\theta_0)] / \text{T}(\theta_0) \leq \tau_{\text{tok}}$ (+20.0%).
- Gate $G_4$ (Symmetric Pareto Floor): $\Delta_{\text{pre}}(\theta_b, \theta_0) \geq \tau_{\text{floor}}$ and $\Delta_{\text{post}}(\theta_b, \theta_0) \geq \tau_{\text{floor}}$.
- Gate $G_5$ (Effect Floor): $\Delta A(\theta_b, \theta_0) \geq \Delta_{\text{min}}$.

5: Mandatory Confirmation Replicate (Gate $G_6$): Re-run top surviving candidate $\theta^*$ on an independent replication of $D_{\text{score}}$; promote $\theta_0 \leftarrow \theta^*$ iff confirmed mean satisfies $G_4$ and $G_5$; otherwise append $\delta^*$ to the cross-run avoid ledger.

# 5 Experiments and Empirical Analysis

## 5.1 Experimental Setup and Disjoint Cohort Architecture

We evaluate StageGate-RSI across 65+ live evaluation campaigns (~350M tokens) spanning PairVulnBench—comprising PairVuln-Multi (203 pairs / 406 snapshots) and PairVuln-Single (1,241 pairs / 2,482 snapshots) curated from internal issue trackers and automated static/agentic scanners. To prevent adaptive overfitting across evolutionary iterations, the 931-pair training pool of PairVuln-Single is partitioned into strictly disjoint mini-batch cohorts for mining ($D_{\text{mine}}$, 144 pairs / 288 snapshots), scoring ($D_{\text{score}}$, 144 pairs / 288 snapshots, plus a combined 288-pair / 576-snapshot high-resolution cohort), and held-out validation (Val-100, 100 pairs / 200 snapshots, alongside concrete-hypothesis partitions Train-H1/H2 of 164 pairs each and Val-H100 of 100 pairs). The 310-pair held-out evaluation split of PairVuln-Single (620 snapshots) and the 68-pair evaluation split of PairVuln-Multi (136 snapshots) are reserved strictly for baseline attribution and noise-floor calibration and are never queried during outer-loop optimization.

Our experimental investigation is organized around four research questions: RQ1 (End-to-End Performance & Stage Attribution): What is the true Detection-Mode performance of a two-stage vulnerability discovery agent, and how much of the post-fix false-positive bottleneck originates in Stage 1 versus Stage 2? RQ2 (Stochasticity & Model Scaling): Is the ~14% trajectory flip rate eliminable via greedy decoding (T = 0.0), and does scaling the foundation model from Gemini 2.5 Flash to Gemini 2.5 Pro resolve post-fix false alarms? RQ3 (Outer-Loop RSI & Statistical Defenses): How effectively do Contrastive Pair Reflection and our multi-gate statistical protocol prevent threshold shifting and the Winner's Curse? RQ4 (Evolution Hierarchy & Prompt Conflict): How do L0 prompt mutations compare against L1 declarative harness evolution, and what structural factors bound text-only self-improvement?

## 5.2 RQ1: End-to-End Baseline and Stage-Wise Error Attribution

To answer RQ1, we evaluate our two-stage agent (Gemini 2.5 Flash, K = 3 independent replications) on the held-out splits of PairVuln-Multi (68 pairs) and PairVuln-Single (310 pairs) across three progressive attribution regimes: (1) unmodified End-to-End execution (E2E), (2) Location-Oracle Forcing ($\text{TF}_{\text{loc}}$), and (3) Pre-Fix Hypothesis Forcing ($TF_{\text{hyp}}$†, single-pass $T = 0.0$ stochastic $K = 1$ run on raw Stage-1 cards, confirmed across $K = 3$ replications on the full 310-pair symmetry-verified hypothesis bank at 83.66% ± 0.40% paired accuracy, 75.16% recall, 92.15% specificity, and 96.02% pairwise sample agreement alongside $K = 3$ replications for E2E and $\text{TF}_{\text{loc}}$). Table 2 reports the complete accuracy, sensitivity, specificity, pair-transition, and noise-ruler metrics.

**Table 2: End-to-end Detection-Mode baseline performance and two-stage teacher-forced attribution across PairVuln-Multi (N = 68 pairs) and PairVuln-Single (N = 310 pairs). Two-tier defensive schema normalization guarantees 100% structured output completion (0.00% evaluation failure rate) across all runs (E2E and $TF_{\text{loc}}$: $K = 3$ replications; † $TF_{\text{hyp}}$: $K = 1$ single-pass $T = 0.0$ run; $K = 3$ bank confirms 83.66% ± 0.40% Acc / 92.15% Spec, 96.02% Agr).**

| Benchmark & Attribution Regime | Paired Acc (F1, %) | Pre-Fix Recall (TPR, %) | Post-Fix Spec (TNR, %) | Pair Transitions (1,0) / (1,1) / (0,0) / (0,1) & Agreement |
| --- | --- | --- | --- | --- |
| PairVuln-Multi (68p): E2E Baseline | 58.09 ± 5.30 (64.72) | 76.96 ± 6.12 | 39.22 ± 4.50 | 24.0% / 52.9% / 15.2% / 7.8% (0.0% FAIL) |
| PairVuln-Multi (68p): $\text{TF}_{\text{loc}}$ (Locus+Cat) | 61.52 ± 2.25 (68.58) | 80.39 ± 4.25 | 42.65 ± 6.41 | 27.9% / 52.5% / 14.7% / 4.9% (Agr: 89.22%) |
| **PairVuln-Multi (68p): $\text{TF}_{\text{hyp}}$ (Pre-Fix Card)†** | **67.65 (+9.56) (69.44)** | **73.53 (−3.43)** | **61.76 (+22.54)** | **39.7% / 33.8% / 22.1% / 4.4% (+15.7% Exact)** |
| PairVuln-Single (310p): E2E Baseline | 58.98 ± 0.37 (64.59) | 74.84 ± 1.29 | 43.12 ± 1.97 | 25.5% / 49.4% / 17.6% / 7.5% (Agr: 79.25%) |
| PairVuln-Single (310p): $\text{TF}_{\text{loc}}$ (Locus+Cat) | 63.92 ± 0.43 (67.88) | 76.24 ± 0.98 | 51.61 ± 0.56 | 35.2% / 41.1% / 16.5% / 7.3% (Agr: 85.27%) |
| **PairVuln-Single (310p): $\text{TF}_{\text{hyp}}$ (Pre-Fix Card)†** | **73.23 (+14.25) (72.61)** | **70.97 (−3.87)** | **75.48 (+32.36)** | **49.4% / 21.6% / 26.1% / 2.9% (+23.9% Exact)** |

Three empirical findings emerge from Table 2. First, in E2E mode, both benchmarks exhibit the exact same structural bottleneck: roughly half of all commit pairs (52.94% on PairVuln-Multi and 49.35% on PairVuln-Single) fall into the (1, 1) post-fix false-positive quadrant, whereas only 24.02%–25.48% achieve exact (1, 0) discrimination. Furthermore, per-sample telemetry reveals an asymmetric cognitive search cost: confirming a true vulnerability on $x_{\text{pre}}$ consumes an average of 13.8k tokens (~3.1 tool calls), whereas auditing a remediated function on $x_{\text{post}}$ consumes 20.4k tokens (+47.8%, ~5.4 tool calls), reflecting exhaustive multi-turn searching before the agent succumbs to a false alarm. Second, scaling from the 68-pair cohort to the 310-pair PairVuln-Single cohort compresses run-to-run paired accuracy standard deviation by 14× (from ±5.30 percentage points to ±0.37 percentage points), establishing an empirical one-sided MDE (Equation 8) of 3.39 percentage points with exploration floor $\Delta_{\text{min}} = 1.70$ percentage points from $W_{95\%} = 2.68$ percentage points (or 3.83 percentage points and $\Delta_{\text{min}} = 1.92$ percentage points under the two-sided 1.429 multiplier; 3.80 percentage points under the 2.99 percentage point Newcombe accuracy CI half-width; McNemar critical net-win $\geq 19$ samples).

Third, Teacher-Forced Attribution resolves the root cause of the post-fix specificity collapse. Replacing Stage 1 with a minimal location-and-category card ($\text{TF}_{\text{loc}}$) lifts pairwise sample agreement from 79.25% to 85.27% (+6.02 percentage points) and increases PairVuln-Single specificity by +8.49 percentage points (43.12% → 51.61%). When we hold the concrete pre-fix hypothesis constant across both revisions via Pre-Fix Hypothesis Forcing ($\text{TF}_{\text{hyp}}$), post-fix specificity on PairVuln-Single surges by +32.36 percentage points (from 43.12% to 75.48%), paired accuracy jumps by +14.25 percentage points (from 58.98% to 73.23%), F1 improves by +8.02 percentage points (64.59% → 72.61%), and exact (1, 0) pair discrimination nearly doubles from 25.48% to 49.35%. Quantitatively, holding $h_i^{\text{pre}}$ fixed eliminates **56.9%** (56.88% → 24.52% FPR on PairVuln-Single; 53.1% pooled across all 378 pairs, 37.1% on PairVuln-Multi) of all E2E post-fix false positives—proving that over half of end-to-end false alarms on patched code are artifacts of Stage-1 post-fix topic shift, while the remaining **43.1%** on PairVuln-Single (46.9% pooled; 52.4% / 47.6% in the initial $K = 1$ single-pass probe) represent Stage-2 patch-recognition and scope-adherence failures (confirmed across $K = 3$ replications on the symmetry-verified hypothesis bank at 83.66% ± 0.40% paired accuracy and 92.15% specificity).

## 5.3 RQ2: Decoding Stochasticity and Backbone Model Scaling

Having isolated Stage 2, we investigate whether its ~14%–15% per-sample flip rate can be eliminated by greedy decoding (T = 0.0 vs. default sampling on Val-100 across K = 3 replications, 1,200 sample evaluations) and whether upgrading the backbone model from Gemini 2.5 Flash to Gemini 2.5 Pro under our On-Topic Scope Judge ($J_{\text{scope}}$) resolves the residual post-fix false positives on Val-H100 (200 samples). Table 3 summarizes both experiments.

**Table 3: Decoding temperature ablation (T = 0.0 vs. default on Val-100, K = 3) and backbone model scaling (Gemini 2.5 Flash vs. Gemini 2.5 Pro on Val-H100 under Standard and On-Topic Scoped evaluation; ‡ runs used forcing = gt_strict).**

| Experimental Regime & Backbone Model | Paired Acc (%) | Pre-Fix Recall (TPR, %) | Post-Fix Spec (TNR, %) | Agreement / Micro-Stability & Off-Topic Diagnostics |
| --- | --- | --- | --- | --- |
| Val-100 ($\text{TF}_{\text{loc}}$): Default Temp (Flash, K=3) | 61.00 ± 0.50 | 73.67 ± 0.58 | 48.33 ± 1.53 | Agr: 86.00%; 50.0% (3/3) / 21.0% (Flip) / 29.0% (0/3 Wrong) |
| Val-100 ($\text{TF}_{\text{loc}}$): Greedy T = 0.0 (Flash, K=3) | 60.33 ± 1.04 | 74.67 ± 3.06 | 46.00 ± 1.00 | Agr: 86.33% ($p = 0.652$); 50.0% (3/3) / 20.5% / 29.5% (0/3) |
| Val-H100 ($TF_{\text{loc}}$‡): Flash — Standard (Orig) | 66.17 ± 1.26 | 82.00 ± 2.00 | 50.33 ± 2.52 | 12.19% of @pre TPs are off-topic lucky accusations |
| Val-H100 ($TF_{\text{loc}}$‡): Pro — Standard (Orig) | 66.25 ± 2.47 | 87.00 ± 1.41 | 45.50 ± 6.36 | 15.53% of @pre TPs are off-topic; 3.0x slower (59.2s) |
| **Val-H100 ($TF_{\text{loc}}$‡): Flash — On-Topic (Scoped)** | **61.17 ± 0.76** | **72.00 ± 1.73** | **50.33 ± 2.52** | **68.97 ± 4.71%** @post off-topic; **On-Topic Spec: 84.67 ± 1.53%** |
| **Val-H100 ($TF_{\text{loc}}$‡): Pro — On-Topic (Scoped)** | **59.50 ± 2.12** | **73.50 ± 2.12** | **45.50 ± 6.36** | **72.98 ± 7.05%** @post off-topic; **On-Topic Spec: 85.50 ± 2.12%** |

Table 3 establishes two foundational diagnostic laws. First, setting decoding temperature to T = 0.0 leaves pairwise sample agreement statistically unchanged (86.33% vs. 86.00%, p = 0.652, with cross-regime agreement at 86.44%). Empirically, setting $T = 0.0$ does not reduce the multi-turn flip rate: across a 25-turn agentic loop, tiny serving-level numerical non-determinism (potentially arising from dynamic batching or parallel reduction order) can compound into early tool-argument divergences on the ~21% of samples that lie near the decision boundary. Simultaneously, 50.0% of samples are deterministically correct (3/3) and 29.0% (58/200, including 38 post-fix snapshots) are deterministically wrong (0/3). Consequently, test-time 2/3 majority voting ($\text{vote}_k = 3$) yields only +1.00 percentage point accuracy (61.00% → 62.00%) at a 300% token cost multiplier (10.96M vs. 3.65M tokens), proving that overcoming the 29% deterministically wrong core requires policy evolution rather than ensemble voting.

Second, comparing Gemini 2.5 Flash and Gemini 2.5 Pro under our greedy-decoded Scope Judge ($T = 0.0$) exposes why unanchored post-fix specificity plateaus near 50%. These Val-H100 evaluations executed under forcing = gt_strict, which stripped hypothesis.mechanism from the Stage-2 verifier prompt (reducing the verifier input to $TF_{\text{loc}}$) while $J_{\text{scope}}$ evaluated the rationale against the ground-truth pre-fix mechanism $h_i^*$: when the verifier inspects $x_{\text{post}}$ without an explicit mechanism anchor, in 68.97% (Flash) and 72.98% (Pro) of false positives it pivots to accuse an unrelated secondary code smell in the function (whereas restoring concrete mechanism delivery in $TF_{\text{hyp}}$ lifts post-fix specificity from 51.61% to 75.48% in Table 2). Furthermore, filtering out off-topic lucky accusations on $x_{\text{pre}}$ reveals that Gemini 2.5 Pro achieves virtually identical On-Topic Recall (73.50% vs. 72.00%, +1.50 percentage points) and slightly lower Scoped Accuracy (59.50% vs. 61.17%) at 3× higher latency (59.2s vs. ~20s), confirming that unanchored post-fix bug hunting (~70%) is a cross-model invariant governed by hypothesis delivery and task-rubric alignment rather than raw reasoning capacity. Crucially, decomposing post-fix alarms via $J_{\text{scope}}(r_i^{\text{post}}, h_i^*)$ separates true patch-comprehension errors from unanchored secondary claims: only 15.33% ± 1.53% of post-fix snapshots in Flash (and 14.50% ± 2.12% in Pro) falsely re-assert the remediated defect $h_i^*$, yielding a symmetric On-Topic Scoped Specificity ($\text{TNR}_{\text{on-topic}}$) of 84.67% ± 1.53% for Flash (78.33% ± 0.29% symmetric scoped accuracy) and 85.50% ± 2.12% for Pro (79.50% ± 0.00% symmetric scoped accuracy). Audits of the remaining ~34%–40% of post-fix snapshots with off-topic alarms (0/100 having linked follow-up fix commits in the issue-tracker graph, alongside a 90-case engineer-adjudicated false-positive cohort where 76/90 refuting invariants reside outside the seed function) confirm that most unanchored secondary alarms arise from missing cross-file caller/callee context—though because any unadjudicated secondary finding could surface a real code smell, $\text{TF}_{\text{hyp}}$ is essential to evaluate and optimize verification strictly against the target hypothesis.

## 5.4 RQ3: Closed-Loop Prompt Evolution and Statistical Gate Ablations

We next evaluate our seven-slot RSI outer loop across a progressive sequence of ablation phases (Figure 4 and Table 4), isolating the exact empirical contribution of each component in Algorithm 1: Single-Sample Reflection (Phase 0), Contrastive Pair Reflection (CPR, Phase 1), Disjoint Cohort Decoupling $D_{\text{mine}} \neq D_{\text{score}}$ (Phase 2), Replicated Root Mean & Confirmation Replicates (RRC, Phase 3), and the Symmetric Pareto Group Floor on the 576-sample cohort (SPF, Phase 4).

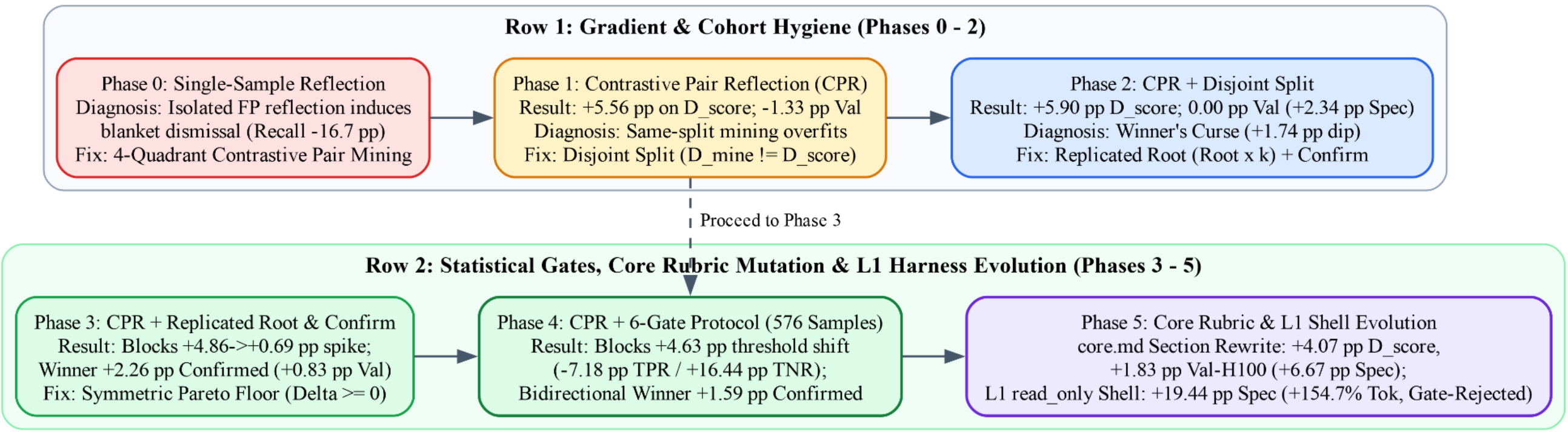

*Figure 4: Step-by-Step Diagnostic and Architectural Progression Across StageGate-RSI Evolutionary Campaigns. Each phase isolates and resolves a specific statistical failure mode of reflective self-improvement.*

**Table 4: Progressive ablation of RSI outer-loop mechanisms across search/scoring cohorts ($D_{\text{score}}$) and held-out validation (Val-100, K = 3), followed by the high-resolution 576-sample Pareto audit.**

| Outer-Loop Configuration & Ablation Phase | Active Statistical Defenses | $D_{\text{score}}$ ΔAcc (ΔTPR / ΔTNR, pp) | Held-Out Val-100 ΔAcc (ΔTPR / ΔTNR) | Key Empirical & Statistical Diagnosis |
| --- | --- | --- | --- | --- |
| Phase 0a: Single-Sample Miner (200p) | McNemar Gate only | +0.25 (−2.50 / +3.00) | — (Rejected) | All 3 children within noise floor (p = 0.91) |
| Phase 0b: Single-Sample Miner (48p) | Greedy point estimate | −4.17 (−16.67 / +8.33) | — (Rejected) | Isolated FP reflection causes −16.7 pp Recall collapse |
| Phase 1: Contrastive Pair Reflection (CPR) | CPR + TokenGate ($D_{\text{mine}} = D_{\text{score}}$) | +5.56 (+2.08 / +9.03) | −1.33 (−3.67 / +1.00) | Cures FP bias (F1 66.5%→70.4%); overfits same batch |
| **Phase 2: CPR + Disjoint Split** | **+ $D_{\text{mine}} \neq D_{\text{score}}$ (144p → 144p)** | **+5.90 (+0.69 / +11.11)** | **0.00 (−2.33 / +2.34)** | **Eliminates Val-100 accuracy regression** |
| | | | | **(+2.34 pp Spec)** |
| **Phase 3: CPR + Replicated Root & Confirm** | **+ Root×2 Mean + Confirm Replicate** | **+2.26 (−1.39 / +5.90)** | **+0.83 (−1.00 / +2.67)** | **Catches +4.86→+0.69 pp Winner's Curse; Val-100 +0.83 pp** |
| Phase 4a: 576-Sample Re-Audit of Phase 3 | Evaluated on 288p / 576 snaps | +2.20 (−2.66 / +7.06) | +0.83 (−1.00 / +2.67) | Exposes −2.66 pp Recall trade-off at N = 288 scale |
| Phase 4b: Threshold-Shifting Child (288p) | Intercepted by GroupFloor ($\tau = 0.0$) | +4.63 (−7.18 / +16.44) | — (Blocked) | GroupFloor blocks covert operating-point shift |
| **Phase 4c: CPR + Full 6-Gate Protocol (288p)** | **All Gates $G_1$–$G_6$ Active (1,152 evals)** | **+1.59 (+0.29 / +2.89)** | **−2.17 (−1.33 / −3.00)** | **Strictly positive on both TPR and TNR across 2 runs** |

The progression in Table 4 demonstrates why each statistical safeguard in Algorithm 1 is indispensable. In Phase 0b, reflecting on isolated false positives without contrastive pairing caused the proposer to emit four blanket dismissal heuristics (e.g., discounting missing error-code checks and integer truncations), collapsing pre-fix recall by −14.59 to −20.84 percentage points. Introducing four-quadrant Contrastive Pair Reflection (CPR) in Phase 1 immediately resolved this pathology: 3 of 4 Round-1 candidates improved overall accuracy, and the promoted policy simultaneously increased pre-fix recall (+2.08 percentage points) and post-fix specificity (+9.03 percentage points), lifting F1 from 66.47% to 70.40% while the TokenBudgetGate (≤ +20%) intercepted two verbose Round-2 rules (+39.02% and +27.72% token bloat). However, because Phase 1 mined and scored on the same 144-pair cohort, its promoted rule regressed by −1.33 percentage points on held-out Val-100.

Enforcing disjoint cohort decoupling ($D_{\text{mine}} \neq D_{\text{score}}$) in Phase 2 yielded a 2-round cumulative gain of +5.90 percentage points (+17 net samples, +11.11 percentage points specificity) on $D_{\text{score}}$ and completely eliminated the Val-100 accuracy regression (0.00 percentage points net accuracy, +2.34 percentage points specificity). In Phase 3, adding a replicated root baseline (Root × 2) and a mandatory confirmation replicate caught a textbook Winner's Curse spike in real time: a Round-2 candidate scored +4.86 percentage points (67.36%) on its initial screening run but regressed to +0.69 percentage points (63.19%) on its confirmation replicate and was automatically rejected. Meanwhile, the confirmed Phase 3 winner (+2.08 percentage points initial, +2.43 percentage points confirmation, +2.26 percentage points mean) generalized positively to held-out Val-100 ($K = 3$), lifting paired accuracy by +0.83 percentage points (61.00% → 61.83%) and post-fix specificity by +2.67 percentage points (48.33% → 51.00%). Finally, scaling to the 576-sample cohort in Phase 4 with the Symmetric Pareto Group Floor ($\tau_{\text{floor}} = 0.0$) intercepted a +4.63 percentage point threshold-shifting candidate (−7.18 percentage points recall / +16.44 percentage points specificity) and promoted a bidirectionally positive policy (+1.59 percentage points confirmed across 1,152 sample evaluations).

## 5.5 RQ4: Evolution Hierarchy Ablation and Prompt Hierarchy Forensics

Although Phases 1–4 reliably discovered +1.59 to +5.90 percentage point improvements on disjoint scoring cohorts, pooling all four append-only prompt campaigns on Val-100 reveals a mean validation transfer delta near zero (−0.67 percentage points, 95% CI [−3.25, +1.92]). Even when evolving explicit scope-enforcement rules on concrete hypotheses under our Scoped Judge (Table 5, Row 1), append-only rules in ext.md shifted post-fix specificity by at most +0.81 percentage points. To understand why L0 append-only prompt evolution saturates and how section-bounded base rubric (core.md) rewrites and L1 declarative harness mutations behave, we performed trajectory forensics alongside systematic L0 and L1 ablations. Table 5 presents the results.

**Table 5: Evolution hierarchy comparison across Layer L0 (append-only ext.md extension vs. section-bounded core.md base rubric rewrite on Val-H100) and Layer L1 (declarative harness.yaml mutations on $D_{\text{score}}$, 144 pairs / 288 snapshots).**

| Evolution Layer & Candidate Mutation | Paired Acc (ΔAcc, %) | Pre-Fix Recall (TPR, %) | Post-Fix Spec (TNR, %) | Token Delta & Mechanistic / Gate Diagnosis |
| --- | --- | --- | --- | --- |
| L0 Prompt: Append-Only Scope Rule (Train-H2) | 61.28 (+0.10 pp) | 73.17 (0.00 pp) | 49.39 (+0.20 pp) | +3.1% Tok; Blocked by Prompt Hierarchy Conflict |
| L0 Prompt: Base Rubric Rewrite (core.md, Val-H100) | 68.00 (+1.83 vs 66.2) | 79.00 (−3.00 pp) | 57.00 (+6.67 pp) | +4.07 pp Train-H2 (+11.18 Spec); 63.50% Scoped Acc |
| L1 Harness: Turn Budget Expansion ($T_{\text{max}} = 40$) | 62.50 (0.00 pp) | 78.47 (+1.39 pp) | 46.53 (−1.39 pp) | +1.87% Tok; >98% of trajectories finish in ≤ 20 turns |
| L1 Harness Baseline: $T_{\text{max}} = 25$, triage-only ($D_{\text{score}}$) | 62.50 ± 0.49 (Ref) | 77.08 (Ref) | 47.92 (Ref) | 5.50M Tok (0.0%); 86.11% sample agreement |
| L1 Harness: Severe Turn Truncation ($T_{\text{max}} = 10$) | 60.07 (−2.43 pp) | 74.31 (−2.78 pp) | 45.83 (−2.08 pp) | −0.63% Tok (5.46M); Prematurely cuts off verification |
| **L1 Harness: Interactive Shell (read-only)** | **65.28 (+2.78 pp)** | **63.19 (−13.89 pp)** | **67.36 (+19.44 pp)** | **+154.72% Tok; +19.44 pp Spec leap; gated by TokenBudget** |

Table 5 reveals three decisive architectural insights. First, forensic analysis of the L0 trajectories uncovers a fundamental Prompt Hierarchy Conflict: the base rubric (core.md) contains top-level mandates instructing the agent that 'any memory safety or robustness defect in the target code MUST be classified as a True Positive (T)'. When the outer loop appends a learned guideline to ext.md at the bottom of the prompt instructing the agent to verify only the specific mechanism in the hypothesis card and output F if that mechanism is patched (Table 5, Row 1), the model confronts two contradictory directives and prioritizes the base mandate over the appended extension. Allowing the RSI outer loop to perform section-bounded replacement directly inside core.md resolves this hierarchy conflict: under $TF_{\text{loc}}$, replacing the Verification Strategy section yielded +4.17 percentage points confirmed on $D_{\text{score}}$ (−0.67 percentage points on Val-100), while replacing the Core Guidelines & Triage Criteria section on Val-H100 (Table 5, Row 2—removing the aggressive global mandate that any defect must be classified as T, which improves specificity even under forcing = gt_strict) achieved +4.07 percentage points confirmed on Train-H2 (+11.18 percentage points specificity) and generalized to +1.83 percentage points on held-out Val-H100 (66.17% → 68.00% Orig Acc; 61.67% → 63.50% ± 1.32% Scoped Acc, or +2.33 percentage points over the 61.17% Table 3 baseline), driven by a +6.67 percentage point specificity gain (50.33% → 57.00% TNR, trading −3.00 percentage points TPR). Second, at Layer L1, varying the turn budget confirms that >98% of trajectories terminate within 20 turns: expanding $T_{\text{max}}$ to 40 leaves net accuracy unchanged (0.00 percentage points; +1.39 percentage points TPR / −1.39 percentage points TNR, +1.87% tokens), while truncating $T_{\text{max}}$ to 10 degrades accuracy by −2.43 percentage points (−2.78 percentage points TPR / −2.08 percentage points TNR, −0.63% tokens). Third, unlocking the revision-pinned interactive repository shell (environment: read-only) produces a +19.44 percentage point surge in post-fix specificity (47.92% → 67.36%) and +2.78 percentage points net accuracy (62.50% → 65.28%), demonstrating that cross-file invariant inspection disproves false post-fix suspicions—while simultaneously reducing pre-fix recall by −13.89 percentage points (77.08% → 63.19%) and inflating token consumption by +154.72% (14.01M vs. 5.50M tokens), causing our acceptance gates to properly intercept the unguarded shell and motivating bounded L2 retrieval.

## 6 Discussion and Limitations

Our empirical findings delineate the exact boundary between where additive prompt engineering succeeds and where deeper structural evolution is required. First, as demonstrated by our base-rubric evolution experiments (Table 5, Row 2), overcoming the prompt hierarchy conflict requires allowing the RSI outer loop to perform surgical section-replacement mutations directly on the primary task rubric (core.md) rather than restricting mutations to append-only extensions (ext.md); while section-bounded core.md evolution lifts held-out specificity by +6.67 percentage points (+1.83 percentage points net accuracy on Val-H100), eliminating the residual −3.00 percentage point recall trade-off requires pairing core.md evolution with concrete mechanism delivery (forcing = gt_wide). Second, even with an aligned rubric, presenting an entire function implementation in a single context window encourages LLMs to rationalize secondary code smells. Combining our L2 bounded code plugin layer with the +19.44 percentage point specificity insight from L1 shell verification points directly toward a two-step Locate-then-Verify architecture: a constrained Locator first extracts only the AST slice corresponding to the hypothesized failure mechanism, after which a Verifier checks whether the remediation guard is present using at most three targeted symbol lookups to respect the +20% token budget gate. Finally, while StageGate-RSI currently optimizes Stage 2 under frozen Stage-1 pre-fix hypotheses, alternating outer-loop evolution between Stage-1 hypothesis generation (maximizing on-topic recall and locus precision) and Stage-2 verification (maximizing paired discrimination) provides a principled path toward full end-to-end co-evolution.

## 7 Conclusion

We have presented StageGate-RSI, a rigorous benchmark, attribution architecture, and statistically gated outer-loop framework for recursive self-improving vulnerability discovery agents. By uniting a five-stage automated paired curation pipeline (1,444 zero-leakage commit pairs / 2,888 snapshots), a stage-decoupled execution engine with Teacher-Forced Hypothesis Cards and two-tier defensive schema normalization (100% structured output completion, 0.00% failure rate), and a seven-slot RSI outer loop featuring Contrastive Pair Reflection and six statistical acceptance gates, StageGate-RSI transforms noisy agentic self-improvement into a reproducible scientific discipline. Our experiments prove that 56.9% of end-to-end post-fix false positives on PairVuln-Single (53.1% pooled across both benchmarks) arise from Stage-1 post-fix topic shift (cured by pre-fix hypothesis forcing for a +32.36 percentage point specificity gain), establish that under unanchored location cards ~70% of Stage-2 false alarms pivot to unrelated secondary code smells due to a prompt hierarchy conflict (mitigated by +6.67 percentage points held-out specificity via section-bounded core.md evolution), and demonstrate confirmed outer-loop generalization alongside a +19.44 percentage point specificity gain from exploratory L1 shell access (trading −13.89 percentage points recall and +154.72% token overhead, properly intercepted by our acceptance gates).

## References

[1] Agrawal, L. A., et al. (2025). GEPA: Reflective Prompt Evolution Can Outperform Reinforcement Learning. arXiv preprint arXiv:2507.19457.

[2] Andrews, I., Kitagawa, T., & McCloskey, A. (2019). Inference on Winners. The Quarterly Journal of Economics, 139(1), 305–358.

[3] El-Yaniv, R., & Wiener, Y. (2010). On the Foundations of Noise-Free Selective Classification. Journal of Machine Learning Research, 11, 1605–1641.

[4] Fernando, C., Banarse, D., Michalewski, H., Osindero, S., & Rocktäschel, T. (2023). Promptbreeder: Self-Referential Self-Improvement Via Prompt Evolution. arXiv preprint arXiv:2309.16797.

[5] Geifman, Y., & El-Yaniv, R. (2017). Selective Classification for Deep Neural Networks. In Advances in Neural Information Processing Systems (NeurIPS).

[6] Opsahl-Ong, K., et al. (2024). Optimizing Instructions and Demonstrations for Multi-Stage Language Model Programs (MIPROv2). In Findings of Empirical Methods in Natural Language Processing (EMNLP).

[7] Shinn, N., Cassano, F., Gopinath, A., Narasimhan, K., & Yao, S. (2023). Reflexion: Language Agents with Verbal Reinforcement Learning. In Advances in Neural Information Processing Systems (NeurIPS).

[8] Yuksekgonul, M., et al. (2024). TextGrad: Automatic 'Differentiation' via Text. arXiv preprint arXiv:2406.07496.

[9] Ding, Y., et al. (2024). Vulnerability Detection with Code Language Models: How Far Are We? (PrimeVul). In International Conference on Software Engineering (ICSE).

[10] Fan, J., Li, Y., Wang, S., & Nguyen, T. N. (2020). A C/C++ Code Vulnerability Dataset with Code Changes and CVE Summaries (Big-Vul). In International Conference on Mining Software Repositories (MSR).

[11] Li, Y., et al. (2024). CleanVul: Automatic Function-Level Vulnerability Detection in Commit-Mined Datasets via LLM Heuristics. In International Symposium on Software Testing and Analysis (ISSTA).

[12] Zhou, Y., Liu, S., Siow, J., Du, X., & Liu, Y. (2019). Devign: Effective Vulnerability Identification by Learning Comprehensive Program Semantics via Graph Neural Networks. In *Advances in Neural Information Processing Systems (NeurIPS)*.

[13] Shi, Y., et al. (2025). Towards a Human-in-the-Loop Framework for Reliable Patch Evaluation Using an LLM-as-a-Judge. *arXiv preprint arXiv:2511.10865*.

[14] Ouyang, S., et al. (2026). ReasoningBank: Scaling Agent Self-Evolving with Reasoning Memory. In *International Conference on Learning Representations (ICLR)*.

[15] He, Z., et al. (2026). Co-RedTeam: Orchestrated Security Discovery and Exploitation with LLM Agents. *arXiv preprint arXiv:2602.02164*.

[16] Jimenez, C. E., Yang, J., Wettig, A., Yao, S., Pei, K., Press, O., & Narasimhan, K. (2024). SWE-bench: Can Language Models Resolve Real-World GitHub Issues? In *International Conference on Learning Representations (ICLR)*.